%% file: arxiv.tex
\documentclass[10pt,twocolumn,letterpaper]{article}
\usepackage[T1]{fontenc}
\usepackage[pagenumbers]{cvpr}
\usepackage{multirow}
\usepackage{capt-of}
\usepackage{microtype}
\definecolor{cvprblue}{rgb}{0.21,0.49,0.74}
\usepackage[breaklinks,colorlinks,allcolors=cvprblue]{hyperref}

\graphicspath{{figures/}}
\input{macros}

\newcommand{\upmimictitle}{UpMimic: Unified Physical Grounding of Heterogeneous Motion and \\ Diverse Shapes in Human--Object Interactions}
\title{\upmimictitle}
\input{authors}
\hypersetup{
  pdftitle={UpMimic: Unified Physical Grounding of Heterogeneous Motion and Diverse Shapes in Human-Object Interactions},
  pdfsubject={Physics-based human-object interaction},
  pdfkeywords={human-object interaction, physics-based animation, humanoid control}
}

\makeatletter
\patchcmd{\@maketitle}{\vskip .375in}{\vskip 0pt}{}{\errmessage{Preprint title spacing patch failed}}
\patchcmd{\@maketitle}{\vspace*{24pt}}{\vspace*{6pt}}{}{\errmessage{Preprint author spacing patch failed}}
\patchcmd{\@maketitle}{\vspace*{12pt}}{\vspace*{0pt}}{}{\errmessage{Preprint teaser spacing patch failed}}
\makeatother

\begin{document}
\twocolumn[{%
\renewcommand\twocolumn[1][]{#1}%
\maketitle
\begin{center}
    \includegraphics[width=\textwidth]{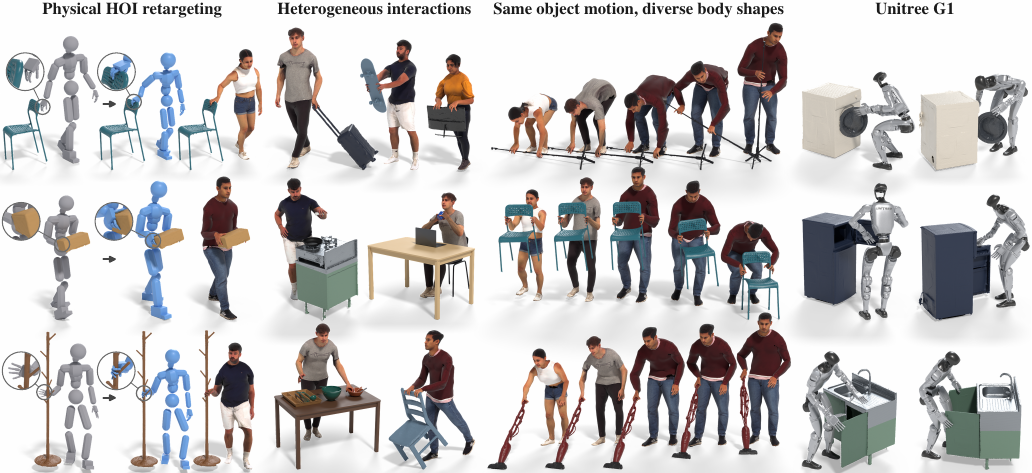}
    \captionsetup{hypcap=false}
    \captionof{figure}{\textbf{One policy for heterogeneous interactions across body shapes.} From left to right: UpMimic transfers imperfect references (grey) to different target bodies (blue, alongside skinned outputs), repairing contact errors and completing finger articulation; executes interactions with diverse objects; and adapts different bodies to the same reference object motion. A separately trained policy applies the same formulation to the Unitree G1 humanoid (right).}
    \label{fig:teaser}
\end{center}%
}]

\upmimiccontactnote
\input{sections/abstract}
\input{sections/intro}

\input{sections/related}
\input{sections/method}
\input{sections/experiments}

\input{sections/conclusion}

{\small
\bibliographystyle{ieeenat_fullname}
\bibliography{main}
}

\clearpage
\appendix
\setcounter{equation}{0}
\setcounter{table}{0}
\setcounter{figure}{0}
\renewcommand{\theequation}{S\arabic{equation}}
\renewcommand{\thetable}{S\arabic{table}}
\renewcommand{\thefigure}{S\arabic{figure}}
\renewcommand{\theHequation}{supp.\arabic{equation}}
\renewcommand{\theHtable}{supp.\arabic{table}}
\renewcommand{\theHfigure}{supp.\arabic{figure}}

\twocolumn[{%
\centering
{\Large\textbf{\upmimictitle}\\
\vspace{0.5em}Supplementary Material\\}
\vspace{1.2em}
\includegraphics[width=0.495\textwidth]{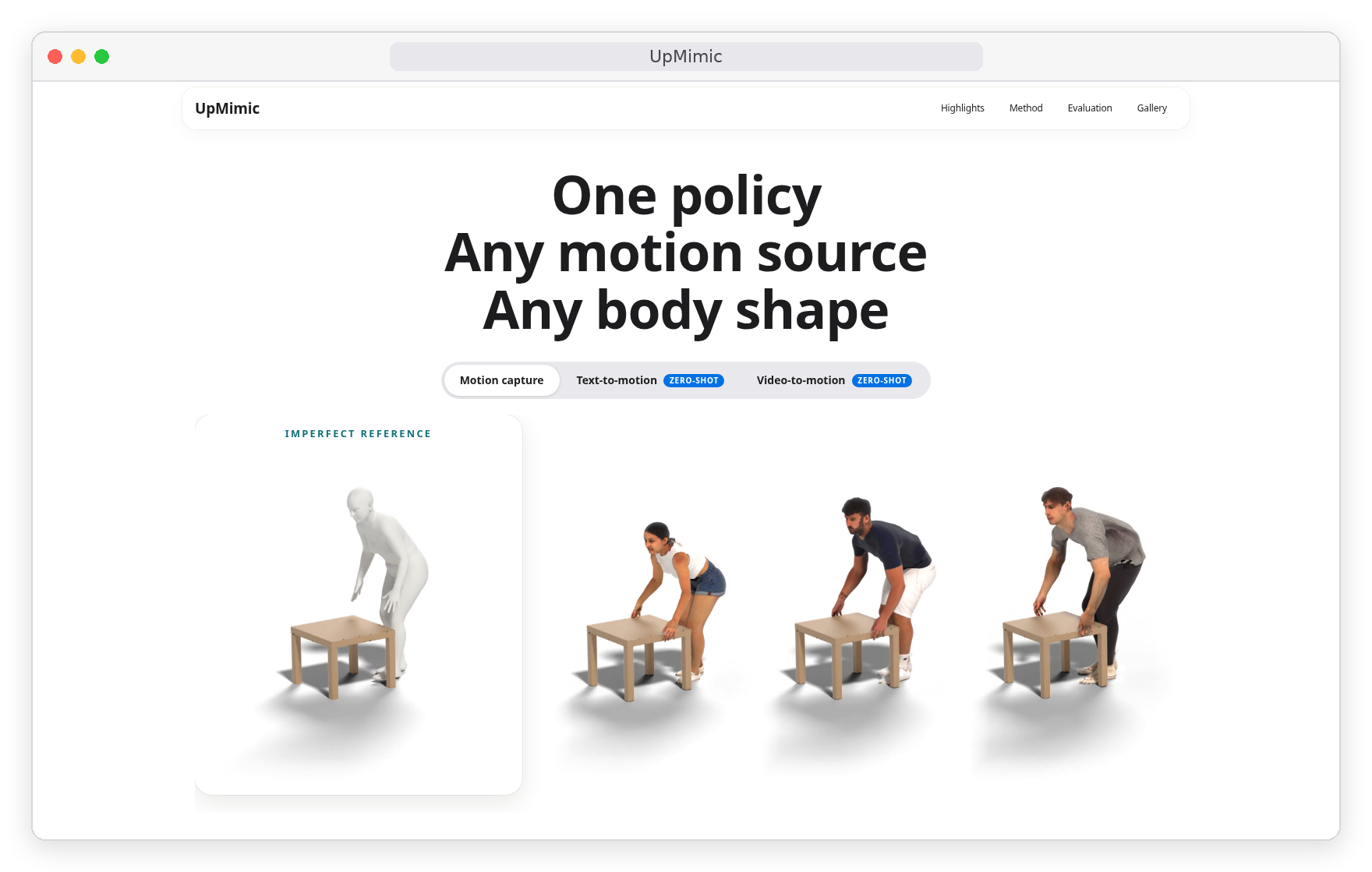}\hfill
\includegraphics[width=0.495\textwidth]{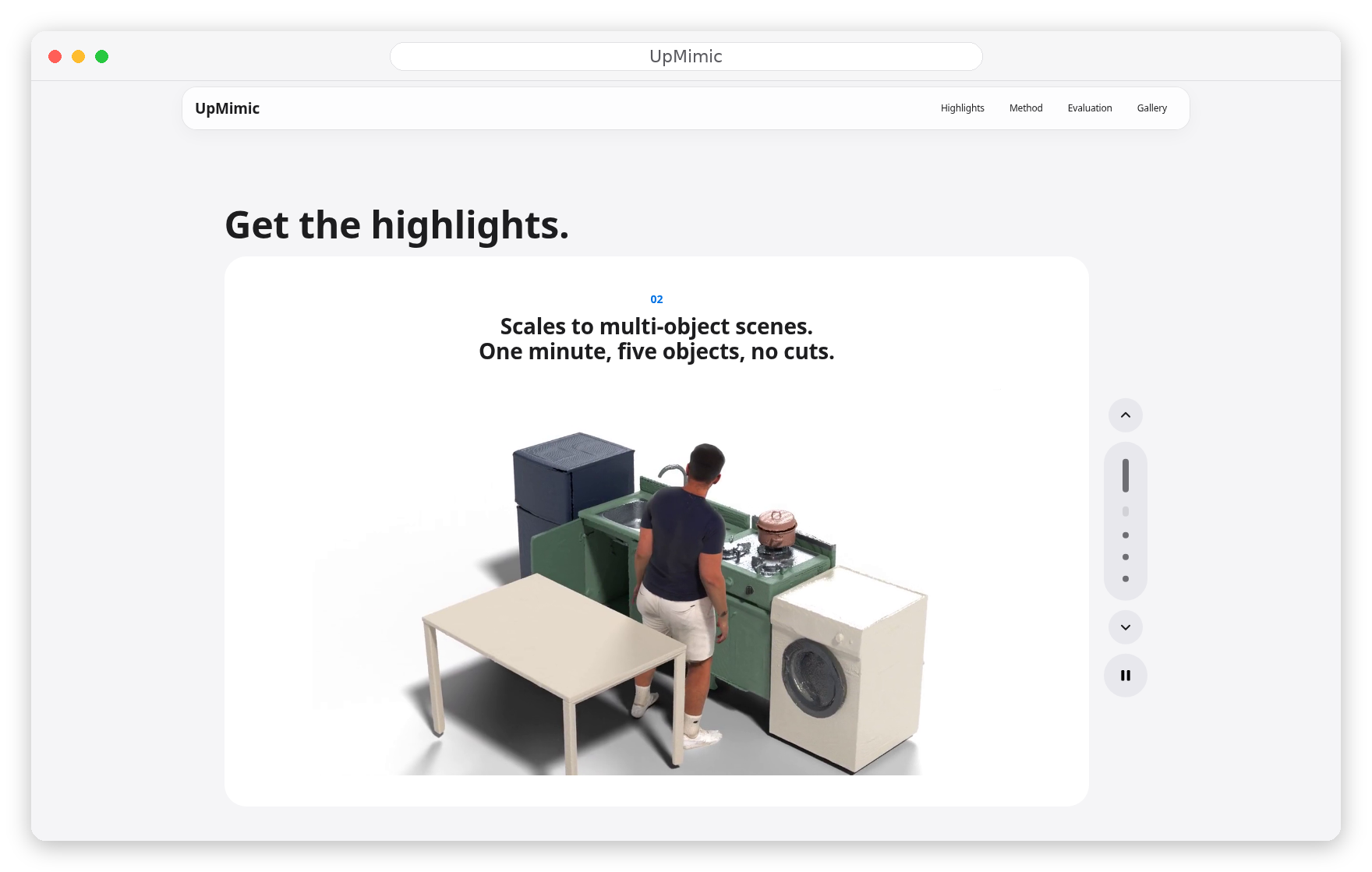}
\captionsetup{hypcap=false}
\captionof{figure}{\textbf{The supplementary web page.} Left: the page opens with one policy executing an imperfect reference on bodies of different shapes, for motion-capture (shown), text-generated, and video-reconstructed references. Right: the second of five highlights, a one-minute kitchen sequence with five objects and no cuts. Further sections present the method, the evaluation, and more results on training motions, zero-shot motions, and the Unitree G1, all as videos.}
\label{fig:webpage}
\vspace{1.2em}
}]

The supplementary material includes the following sections and the project web page at \url{https://yuxuan-xue.com/upmimic/} (\cref{fig:webpage}), which presents our results as videos and is best viewed in a desktop browser.
These sections give the reward terms and their definitions (\cref{sec:appendix:reward,sec:appendix:defs}), implementation details (\cref{sec:appendix:impl}), and evaluation details with additional results (\cref{sec:appendix:eval}).
\input{sections/appendix}

\end{document}

%% file: macros.tex
\newcommand{\method}{UpMimic\xspace}

%% file: authors.tex
\newcommand{\upmimiccontactemail}{yuxuan.xue@impossible.place}
\newcommand{\upmimiccontactnote}{%
  \begingroup
  \renewcommand{\thefootnote}{\fnsymbol{footnote}}%
  \footnotetext[1]{Email: \href{mailto:\upmimiccontactemail}{\texttt{\upmimiccontactemail}}}%
  \endgroup
}
\author{%
Junyu Zhang\textsuperscript{1}\quad Sirui Xu\textsuperscript{4}\quad Margaret Kostyrko\textsuperscript{1}\quad Xiaohan Zhang\textsuperscript{1}\quad Shichen Liu\textsuperscript{1}\\
Kai Xu\textsuperscript{1}\quad Yu-Xiong Wang\textsuperscript{4}\quad Liangyan Gui\textsuperscript{4}\quad Gerard Pons-Moll\textsuperscript{2,3}\quad Yuxuan Xue\textsuperscript{1,*}\\[0.1em]
{\small\textsuperscript{1}Impossible Inc.\qquad\textsuperscript{2}University of T\"ubingen, T\"ubingen AI Center}\\
{\small\textsuperscript{3}Max Planck Institute for Informatics, Saarland Informatics Campus\qquad\textsuperscript{4}University of Illinois Urbana-Champaign}\\[0.1em]
{\small\url{https://yuxuan-xue.com/upmimic/}}%
}
\hypersetup{pdfauthor={Junyu Zhang, Sirui Xu, Margaret Kostyrko, Xiaohan Zhang, Shichen Liu, Kai Xu, Yu-Xiong Wang, Liangyan Gui, Gerard Pons-Moll, Yuxuan Xue}}

%% file: sections/abstract.tex
\begin{abstract}
Human–object interaction references from motion capture, video reconstruction, and generative models often contain inaccurate contacts and missing finger articulation. Reusing them on different body shapes introduces further mismatches in reach and contact. 
We present \textbf{\method}, a unified physics-based framework that learns a single shape-conditioned policy to execute heterogeneous interaction references while repairing these errors during simulation.
UpMimic adapts a pretrained body controller through interaction features and bounded reference corrections, while object-relative grasp targets guide hand motion independently of demonstrated finger articulation. A jointly learned preparation phase, \emph{pretrack}, establishes initial contacts before tracking and receives learning signals from subsequent execution.
The framework requires neither subject-specific physical teachers nor separate full-body trajectory optimization for each target shape.
Trained directly on diverse, noisy datasets,
\method turns unseen text-generated motions and video reconstructions, including interactions with entirely novel objects, into physically plausible interactions complete with functional finger articulation.
We show that one policy achieves success rates of 90.1\% on held-out captured interactions, with strong zero-shot generalization at 89.7\% on novel text-generated motions, and 70.0\% on video-reconstructed interactions with unseen objects. To demonstrate applicability beyond the human body, we train the framework for the Unitree G1 humanoid with dexterous hands. These results support unified physical execution and interaction adaptation across motion sources and body shapes.

\end{abstract}

%% file: sections/intro.tex
\section{Introduction}
\label{sec:intro}

 Human--object interaction (HOI) motions provide valuable demonstrations for animation, AR/VR, and robotics. However, captured, reconstructed, or generated HOI motions often exhibit inaccurate contacts, foot sliding, and missing finger articulation, complicating their physical execution. Recordings are also fundamentally tied to the body shapes of the captured participants, limiting the diversity of available interaction data. Our goal is to execute such \emph{heterogeneous motions} physically on simulated humanoids of any target body shape, ensuring coordinated body, hand, and object motion.
 
Generality across motion sources and body shapes presents a coupled challenge. Different sources contain different activities, objects, and reconstruction artifacts, while body shape changes both the geometry and dynamics of execution. The same reference joint rotations can leave a shorter character unable to reach an object and a taller character penetrating it. A policy must therefore preserve the demonstrated activity while adapting how the body establishes and maintains contact. Following the reference too closely retains its errors; unrestricted departures risk losing the intended interaction.

Existing approaches provide complementary capabilities. Physics-based interaction imitation uses tracking and contact objectives to execute demonstrations~\cite{wang2023physhoi}, while InterMimic~\cite{xu2025intermimic} learns subject-specific physical teachers before training a shared student. Kinematic interaction retargeting adjusts trajectories to preserve body–object relationships before execution~\cite{yang2025omniretarget,cao2026weave,sun2026dexweave}, and shape-conditioned controllers support body variation in motion tracking~\cite{luo2023phc}. We investigate \emph{whether one interaction policy can combine breadth across heterogeneous references with adaptation across body shapes}, without requiring subject-specific physical teachers or a separate trajectory-correction stage for each target body.

We introduce \textbf{\method}, a unified physics-based framework trained on pooled interaction references from multiple datasets. Given a reference and a target body shape, its joint rotations and root trajectory are replayed through the target body’s forward kinematics. The policy repairs the resulting interaction errors during simulation. A pretrained shape-conditioned body controller supplies motion-tracking capability, while interaction features and bounded reference corrections adapt its behavior around grasp windows. Tracking rewards remain defined against the original reference, preserving the demonstrated motion as the policy adjusts its execution.

Object-relative grasp guidance connects this body adaptation to hand control. \method synthesizes wrist and finger targets from object geometry near the reference wrists, replacing unreliable demonstrated finger articulation. These targets are defined relative to the object and shared across target bodies, allowing the policy to adapt the body’s reach while retaining object-relative contact guidance. Grasp synthesis is performed in preprocessing; the full-body trajectory is not separately optimized for each target shape.
For references that begin in contact, a learned \textbf{pretrack} phase prepares the interaction before tracking advances. The reference frame is held while the policy establishes contact under temporary object stabilization. Preparation and tracking form one episode, so pretrack actions receive credit from subsequent tracking rewards. This encourages initial states that support the interaction’s execution.

Our experiments demonstrate both the breadth of a single UpMimic policy and its ability to adapt interactions across body shapes. Evaluated on five unseen body shapes, the policy achieves success rates of 90.1\% on held-out captured interactions~\cite{xu2025interact}, 70.0\% on video-reconstructed interactions with \emph{unseen} objects~\cite{nvidia2026formhoi}, and 89.7\% on text-generated motions~\cite{wang2026light}, each measured within eight attempts. Neither video-reconstructed nor text-generated motions are used for policy training. The policy also adapts body and hand motion to track the same reference object trajectory across bodies spanning approximately 1.5--1.9\,m in height. To assess applicability to a different morphology, we additionally demonstrate interaction tracking with a separately trained Unitree G1 policy using the same formulation and kinematically retargeted references~\cite{zhang2026intermimicgen}. In summary, our contributions are:
\begin{itemize}
    \item \textbf{A unified formulation} of physics-based HOI retargeting: a single policy retargets heterogeneous HOI motions to diverse body shapes by executing them, with reference motions replayed via forward kinematics and repaired during execution, and a learned \emph{pretrack} phase that reduces initialization artifacts before tracking.
    \item \textbf{A policy architecture} that adapts a pretrained shape-conditioned body controller using bounded residual corrections and follows contact guidance inferred from references and object geometry.
    \item \textbf{An evaluation across motion sources and embodiments}: one policy handles motion capture, video reconstructions, and text-generated motions on unseen body shapes and with unseen objects, and the same formulation, trained separately, drives the Unitree G1 humanoid.
\end{itemize}

%% file: sections/related.tex
\section{Related Work}
\label{sec:related}

\begin{figure*}[t]
    \centering
    \includegraphics[width=\linewidth]{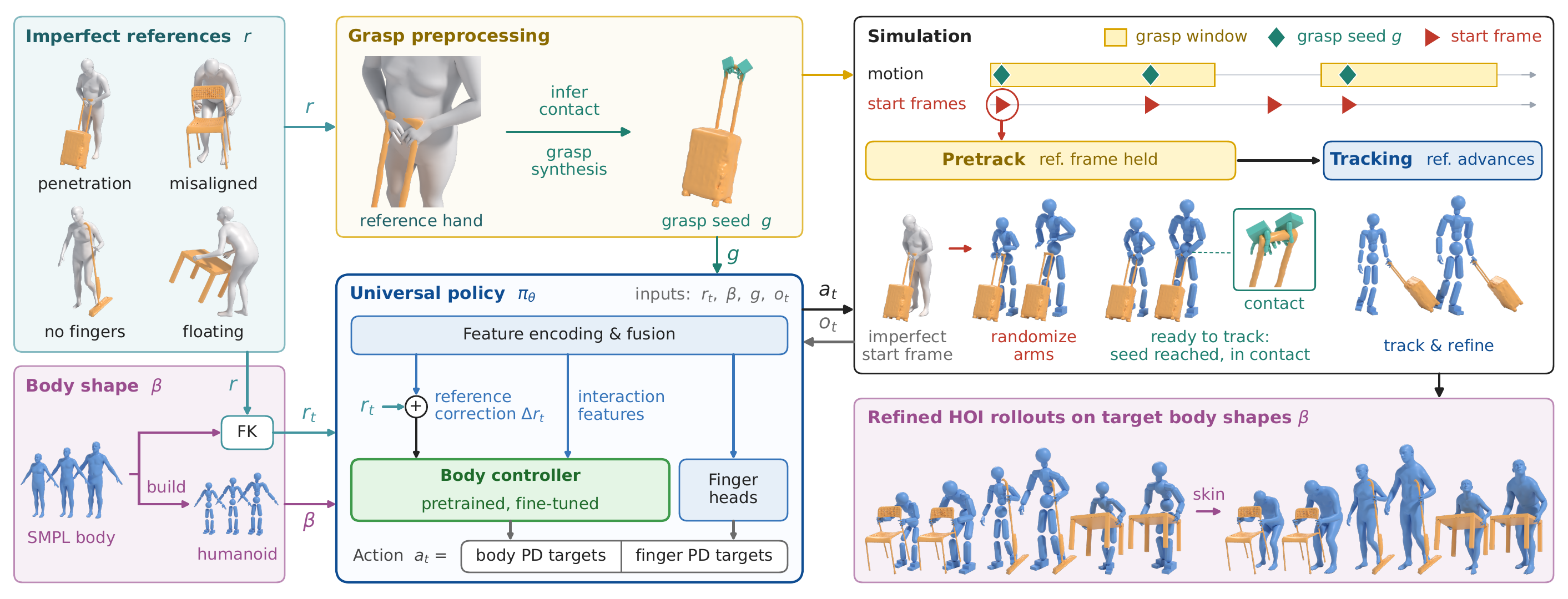}
    \caption{\textbf{Overview of UpMimic.} Reference motion $r$ is replayed on target shape $\beta$ through forward kinematics, while object-relative grasp seeds $g$ are synthesized in preprocessing. A shared policy combines reference, shape, grasp guidance, and simulated-state information to adapt a pretrained body controller and predict finger targets. For episodes starting in contact, \emph{pretrack} holds the reference while the policy establishes contact; tracking continues from the reached physical state. Bottom right: simulated and skinned rollouts on diverse bodies.}
    \label{fig:pipeline}
\end{figure*}

\noindent\textbf{Physics-based interaction control.}
DeepMimic~\cite{peng2018deepmimic} combines motion imitation and task rewards; PHC~\cite{luo2023phc} learns broad motion-tracking and recovery skills, and PULSE~\cite{luo2024pulse} distills them into a latent space, while adversarial priors~\cite{peng2021amp,peng2022ase} learn reusable skills from unstructured motion.
Structured finetuning methods also adapt pretrained networks to downstream tasks~\cite{qiu2023oft,liu2024boft}.
Pretrained trackers are extended by motion inpainting~\cite{tessler2024maskedmimic}, by residual learning~\cite{zhao2025resmimic,park2026maskadapt}, by a unified body-and-hand latent space with pre-grasp guidance~\cite{luo2024omnigrasp}, and by coordinating body and hand priors~\cite{li2026coordex}; interaction control has also been broadened to partial or goal-based specifications~\cite{tessler2025maskedmanipulator,xu2026interprior,pan2025tokenhsi}, to skills learned from sparse and noisy demonstrations~\cite{yu2025skillmimicv2}, and to language~\cite{han2026lyric}.
For imitating interaction references, PhysHOI~\cite{wang2023physhoi} guides imitation with contact graphs.
InterMimic~\cite{xu2025intermimic} learns subject-specific teachers to retarget and refine demonstrations, then trains a shared student using their rollouts, action supervision, and reinforcement learning.
InterMimicGen~\cite{zhang2026intermimicgen} retargets consolidated interaction recordings to a humanoid robot, trains a generalist tracker, and iteratively expands the data with variations whose simulated execution succeeds.
Grasp candidates can be generated by optimization~\cite{wang2023dexgraspnet}, also at the contact phases of generated interactions~\cite{wu2025humanlevel}.
We share the objectives of physical refinement and hand completion, and study how far one policy can go without a separate correction stage: it adapts a pretrained motion imitator, uses such grasp candidates as contact guidance, and is trained directly on the pooled references, learning pretrack and tracking jointly.

\noindent\textbf{Body shape and interaction retargeting.}
Controllers that cover a range of body shapes have been studied for motion without objects~\cite{won2019bodyshape,luo2023phc}.
For interactions, InterMimic~\cite{xu2025intermimic} tailors its teachers to each recorded subject while all policies share one base human model, which converts interactions from different human shapes into a unified base shape.
Executing an interaction on another body is otherwise prepared kinematically: OmniRetarget~\cite{yang2025omniretarget} optimizes over an interaction mesh that preserves the spatial relations between the body, the object, and the terrain, and Weave~\cite{cao2026weave} and DexWeave~\cite{sun2026dexweave} combine interaction-preserving retargeting with direct policy training.
UMR~\cite{cao2026umr} retargets motions and their interaction contacts to humanoids of different sizes through learned point-cloud correspondence, HOI-Retarget~\cite{shin2026hoiretarget} optimizes the robot motion with a cost that keeps each contact near its target in the object frame, and ReCHOIR~\cite{kim2026rechoir} retargets an interaction together with the object trajectory to characters with different skeletons.
Their retargeting stages produce kinematic references, and physical execution is a separate step.
Concurrently, InfCoiL~\cite{zou2026infcoil} conditions a controller on body shape for text-driven interaction, where a planner generates a new reference for each body and the controller is distilled from subject-specific teachers; it does not transfer a given interaction to another body.
For human bodies of different shape we merge the two steps: the reference is replayed on the target body by forward kinematics, and retargeting happens during physical execution, with one policy trained without teachers and evaluated on unseen subjects.
For the Unitree G1 we do rely on kinematically retargeted references~\cite{zhang2026intermimicgen,yang2025omniretarget}, and use that embodiment only to test our learning formulation on a different body and hand.

\noindent\textbf{Interaction data and reconstruction.}
Paired human--object recordings~\cite{taheri2020grab,bhatnagar22behave,huang2022intercap,zhang2023neuraldome,zhao2023im,jiang2022chairs,li2023omomo,lv2024himo} support interaction synthesis.
Tools for standardizing and visualizing heterogeneous recordings facilitate their reuse~\cite{xue2025hoiblender}.
InterAct~\cite{xu2025interact} standardizes multiple data sources and uses optimization to correct interaction artifacts and hand motion, and MOCHI~\cite{lee2026mochi} recovers hand grasps and refines the full-body motion of noisy captures.
Human--scene reconstruction recovers people and their surroundings from images and videos~\cite{chen2026human3r,ym2025physic,ym2026graft}.
Interactions are also generated by kinematic models~\cite{xu2023interdiff,diller2024cghoi,wang2026light}, reconstructed from video with physics as a final projection step~\cite{zhao2026real2sim} or inside the reconstruction loop~\cite{cao2026hsimul3r}. Physics-based tracking has also been used to correct generated motions, for terrain traversal~\cite{xu2025parc} and in a closed loop with a text-driven planner~\cite{tevet2025closd}.

Reconstruction of human geometry and motion~\cite{xue2023nsf,xue2026georelight,xue2022eventcontours,xue2024elnr} and avatar generation~\cite{xue2024human3diffusion,xue2025gen3diffusion,xue2025infinihuman} provide digital bodies with diverse geometry and appearance.
Controllable visual synthesis further supports variations in object geometry~\cite{he2026geoedit}, lighting~\cite{ma2026livelight}, and reference motion or pose~\cite{ma2026fastvmt,hu2026controlevents}.
For visualization, the clothed bodies in \cref{fig:teaser} are rendered with the textured SMPL-X+D registrations~\cite{kostyrko2026avaimg, wang20244ddress}.

%% file: sections/method.tex
\section{Method}
\label{sec:method}

\subsection{Problem Formulation}
\label{sec:method:problem}

Given an interaction reference and a target body shape $\boldsymbol{\beta}$, \method produces a simulated rollout that preserves the demonstrated activity while adapting its contacts. One policy is shared across heterogeneous references and target shapes. Inputs comprise body and object trajectories and the object geometry; reference finger motion is discarded because it is unreliable. The target shape specifies gender and 16 SMPL-X shape coefficients~\cite{pavlakos2019smplx} and can differ from that of the recorded subject.

\noindent\textbf{Reference replay.}
Without per-target-body trajectory optimization, reference joint rotations $\mathbf{\hat{q}}_t$ and root translation $\mathbf{\hat{p}}^{\mathrm{root}}_t$ are replayed through the target body’s forward kinematics (FK):
\begin{equation}
\mathbf{r}_t=\mathrm{FK}_{\boldsymbol{\beta}}\bigl(\mathbf{\hat{q}}_t,\mathbf{ \hat{p}}^{\mathrm{root}}_t\bigr).
    \label{eq:shapefk}
\end{equation}
A constant vertical offset aligns the body with the floor. Body-dependent reach errors compound imperfect reference contacts; the policy repairs mismatches during execution.

\noindent\textbf{Policy and Simulation.}
At step $t$, the policy observes the simulated humanoid and object state  $\mathbf{o}_t$, future reference body motion $\mathbf{r}_t$, contact guidance $\mathbf{g}_t$, target shape $\boldsymbol{\beta}$, and a phase flag $\phi_t\in\{\text{pretrack},\text{track}\}$:
\begin{equation}
    \mathbf{a}_t\sim\pi_\theta(\,\cdot\mid \mathbf{o}_t,\mathbf{r}_t,\mathbf{g}_t, \boldsymbol{\beta},\phi_t).
    \label{eq:policy}
\end{equation}
Actions specify body and finger targets for joint PD controllers. Shape determines body geometry and mass at constant density. Objects respond only to contact, except for a temporary stabilizing wrench during pretrack and before the first reference contact. \Cref{fig:pipeline} summarizes the framework.

\begin{figure*}[t]
    \centering
    \includegraphics[width=\linewidth]{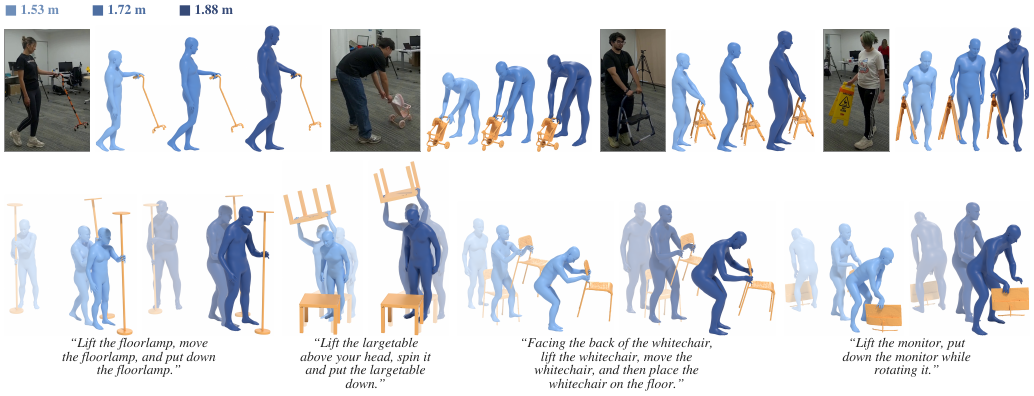}
    \caption{\textbf{Zero-shot execution across motion sources, objects, and body shapes.} \textbf{Top:} video-reconstructed FORM-HOI references with unseen objects, shown beside source video frames. \textbf{Bottom:} text-generated references with training objects, accompanied by their text prompts. Neither motion source is used for policy training. The same policy executes these references on unseen bodies; darker blue indicates taller bodies, and lighter temporal copies indicate earlier moments.}
    \label{fig:qualitative}
\end{figure*}
\subsection{Adapting a Pretrained Body Controller}
\label{sec:method:priors}
Learning balance, tracking, and interaction simultaneously makes exploration difficult. We therefore initialize a body controller~\cite{luo2023phc} from a shape-conditioned motion imitator pretrained on AMASS~\cite{mahmood2019amass}. During interaction training, we fine-tune its weights and adapt it through interaction-feature injection and bounded reference corrections.

\noindent\textbf{Interaction adaptation. }
Encoders process body/reference, object, and left- and right-hand observations. Their fused feature $z_t$ conditions two adaptation paths. First, an adapter $A_\theta$  injects interaction information into the controller’s last hidden layer:
\begin{equation}
    h_L=\sigma\bigl(W_L h_{L-1}+b_L+A_\theta(z_t)\bigr).
    \label{eq:adapter}
\end{equation}
Its output layer is initialized to zero, initially leaving this computation unchanged. Second, a head \(B_\theta\) adjusts upper-body reference targets near grasp windows. For link \(b\in\mathcal U\) at future frame \(t+k\),
\begin{equation}
\tilde{p}^{\,b}_{t+k}=p^{\,b}_{t+k}+m^{b}_{t+k}\,\delta\,\tanh\bigl(B_\theta(z_t)\bigr)_{b},\qquad b\in\mathcal{U},
    \label{eq:refcorr}
\end{equation}
where \(\delta\) bounds the correction and \(m^b_{t+k}\) activates it around the corresponding hand’s grasp windows. Rotation targets receive analogous corrections. The controller receives the corrected reference \(r+\Delta r\), but body-tracking rewards remain defined against the uncorrected reference \(r\).

\noindent\textbf{Finger control.} Separate hand heads predict finger targets from \(z_t\) and their hand observations. The action concatenates these with the adapted controller’s body targets.

\subsection{Contact Guidance}
\label{sec:method:guidance}
Reliable hand motion is difficult to obtain across heterogeneous interaction sources: fingers are often occluded by the object, and many references provide no finger articulation. Replaying the body motion on another shape further changes the hand’s position relative to the object. Body tracking alone therefore provides neither reliable finger targets nor sufficient guidance for establishing the intended contact. We instead construct grasp seeds and contact regions from the reference wrists and object geometry. Both are expressed in the object frame and shared across bodies, while the policy adapts body reach and posture.

\noindent\textbf{Grasp seeds. }
For each hand, reference proximity identifies contact intervals; intervals admitting an enclosing grasp define grasp windows. Within each window, selected keyframes, or seed frames, provide initial wrist configurations for synthesizing grasps  $g=(T^{\mathrm{w}},q^{\mathrm{f}})$, comprising an object-relative wrist pose and finger angles. Optimization adapted from DexGraspNet~\cite{wang2023dexgraspnet} combines contact, penetration, and reference-proximity energies, followed by scene checks for candidate selection. The seed provides a hand configuration that replaces unreliable source finger motion. 

\noindent\textbf{Contact regions.} Matching a grasp seed encourages a particular configuration, but we also need to assess whether the hand maintains contact at the reference-associated object location as the interaction progresses. For each frame, we therefore store a contact region containing object surface points within reach of the reference palm. A simulated hand covers this region when its corresponding reach sphere intersects it. Coverage is used in training-time transitions from pretrack and in tracking termination, complementing the grasp-configuration objective.

\noindent\textbf{Guidance rewards. } A grasp reward encourages agreement with the seed’s wrist pose and finger landmarks, while a finger-contact reward encourages finger pads to touch the object within the contact region. Interaction-graph and contact-graph rewards~\cite{wang2023physhoi,xu2025intermimic} preserve body–object spatial relationships and reference contact labels. Together, these objectives guide hand articulation and contact realization while retaining the demonstrated interaction.

\subsection{Pretrack: A Stable Start}
\label{sec:method:pretrack}
Starting an episode directly at a reference frame in contact places the simulated hands at a pose recorded for another body, often with imprecise hands; the first frames then begin in penetration or without contact.
Whenever an episode starts at such a frame, it therefore begins with pretrack: the reference frame is held, the arms are sampled around their reference configuration while the rest of the body and the object start from the reference, and a stabilizing wrench keeps the object near its reference pose.
During pretrack, the policy brings the hands onto their grasp seeds and the body into a physically valid state that realizes the held frame.
Because pretrack and the tracking that follows form one episode, the return of a pretrack action includes the later tracking rewards, and the policy learns to reach states from which the interaction can be tracked well, not merely states that match the held frame.

\noindent\textbf{Switching to tracking and start frames.}
When the pretrack time expires, the wrench is removed and the resulting state is scored as the first tracking frame: the switch to tracking is accepted only if every active hand covers its region and touches the object, and no termination condition of tracking fires.
During training, a rejected switch terminates the episode.
Tracking then starts from the physical state reached by the same policy: positions and velocities carry over, and only the phase flag changes while the reference starts to advance.
An episode never returns to pretrack; later grasp windows are handled during tracking.
Episodes start by reference state initialization~\cite{peng2018deepmimic} at one of the \emph{start frames} of a motion (\cref{fig:pipeline}): its first frame, a frame shortly before a grasp window, or a seed frame.
If a hand is in contact at the start frame, as at every seed frame, the episode begins with pretrack; otherwise it tracks directly, so that the policy also practices the approach while tracking.

\subsection{Rewards and Training}
\label{sec:method:learning}
The reward is a weighted sum of tracking and guidance terms minus regularization costs,
\begin{equation}
    R_t=\sum_{i}w_i\,R^{i}_t-\sum_{j}\lambda_j\,C^{j}_t.
    \label{eq:reward}
\end{equation}
The form of every term, its weight, and the phase in which it is active are given in the supplementary material.

\noindent\textbf{Tracking.}
Body tracking uses exponential kernels on the position, rotation, and angular-velocity errors of the non-finger links; the object is tracked in position, orientation, surface points, and velocity, with kernel widths that shrink with object size.
A support surface in the reference, such as a table, is part of the simulated scene.
An object that rests untouched in the reference is held in place by a stabilizing wrench until the reference first touches it, since imperfect object models do not always rest stably.

\noindent\textbf{Joint regularizers.}
Global tracking terms do not prevent a joint from reaching an implausible angle when that helps to hold the object, most visibly a hyperextended knee.
Two terms act on the local rotation of each joint relative to its parent, without imposing hard limits.
A \emph{joint-range prior} penalizes, linearly, the amount by which this rotation leaves a band estimated from AMASS and the interaction datasets.
A \emph{normalized rotation} term rewards agreement with the reference in local rotation, with each joint's error divided by the typical mobility of that joint in the data, so that joints with little natural mobility are tracked more tightly.
The remaining costs are standard: action rate for body and fingers, deviation of an idle hand from its rest pose, foot-contact mismatch, mechanical power, and joint acceleration.

\noindent\textbf{Termination and optimization.}
Early termination~\cite{peng2018deepmimic} ends a tracking episode when the body or the object departs from the reference or when a required contact is lost.
There is no bank of subject-specific teachers and no distillation stage: after motion pretraining, one policy is trained directly on the pooled references of all sources and bodies.

\noindent\textbf{Output.}
\label{sec:method:output}
The output is a \emph{refined HOI rollout}, the simulated trajectory of the humanoid, its fingers, and the object for one reference and body shape; its joint transforms drive the SMPL-X surface~\cite{pavlakos2019smplx} through linear blend skinning.

%% file: sections/experiments.tex
\section{Experiments}
\label{sec:experiments}

We evaluate whether one policy executes heterogeneous interaction references across body shapes, generalizes to unseen motion sources and objects, and repairs contact errors. We compare with InterMimic and analyze the components supporting successful completion and execution quality.

\subsection{Experimental Setup}
\label{sec:exp:setup}
\paragraph{Data.}
We train on six datasets consolidated by InterAct~\cite{xu2025interact} (OMOMO~\cite{li2023omomo}, GRAB~\cite{taheri2020grab}, BEHAVE~\cite{bhatnagar22behave}, InterCap~\cite{huang2022intercap}, NeuralDome~\cite{zhang2023neuraldome}, and IMHD~\cite{zhao2023im}) together with HiPHI~\cite{ji2026hiphi}, yielding 13,549 training and 418 held-out test motions over 157 objects. We use InterAct’s standardized references without additional full-body trajectory optimization for each target shape. We also evaluate on two unseen motion sources: 3,120 text-generated LIGHT~\cite{wang2026light} motions using OMOMO objects, and 1,485 video-reconstructed FORM-HOI~\cite{nvidia2026formhoi} motions involving unseen objects. 

\begin{figure}[t]
    \centering
    \includegraphics[width=\linewidth]{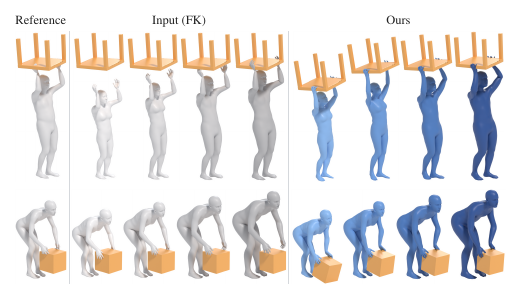}
    \caption{\textbf{Repairing interaction errors across body shapes.} A reference (left) is replayed through forward kinematics on four unseen bodies of 1.53, 1.66, 1.79, and 1.88\,m (middle), then executed by UpMimic (right). Body-dependent reach errors leave hands separated from or penetrating the table (top) and box (bottom). The policy adapts body and hand motion to establish contact while tracking the reference object motion.}
    \label{fig:replay}
\end{figure}

\noindent\textbf{Body shapes.}
Training uses 504 adult body shapes from AMASS and the interaction datasets. A disjoint pool of 50 subjects from FORM-HOI, HUMOTO~\cite{lu2025humoto}, and ParaHome~\cite{kim2024parahome} supplies unseen shapes. For each pool, we evaluate five bodies at the 5th, 20th, 50th, 80th, and 95th height percentiles. Unless stated otherwise, evaluation uses the unseen bodies.

\noindent\textbf{Metrics and Implementation.}
Following~\cite{xu2025intermimic}, each motion is attempted eight times per body, beginning at its first frame. Success requires completing the evaluated sequence within tracking thresholds while maintaining required hand contacts in their reference-associated regions, allowing brief contact gaps.
\emph{Succ@8} (\%) is the percentage of motions with at least one successful execution among eight attempts, computed separately for each body and averaged over the five bodies.
$E_h$ and $E_o$ (cm) are the mean body-joint position error and the mean distance between corresponding object surface points, computed on the best attempt of each motion.
Policies run in Isaac Sim at 120 Hz simulation and 30 Hz control. Variants are trained to convergence rather than an equal sample budget. Further details are in the supplementary material.

\subsection{Unified Policy and Generalization}
\label{sec:exp:main}
\input{tables/main_results}

\begin{figure}[t]
    \centering
    \includegraphics[width=\linewidth]{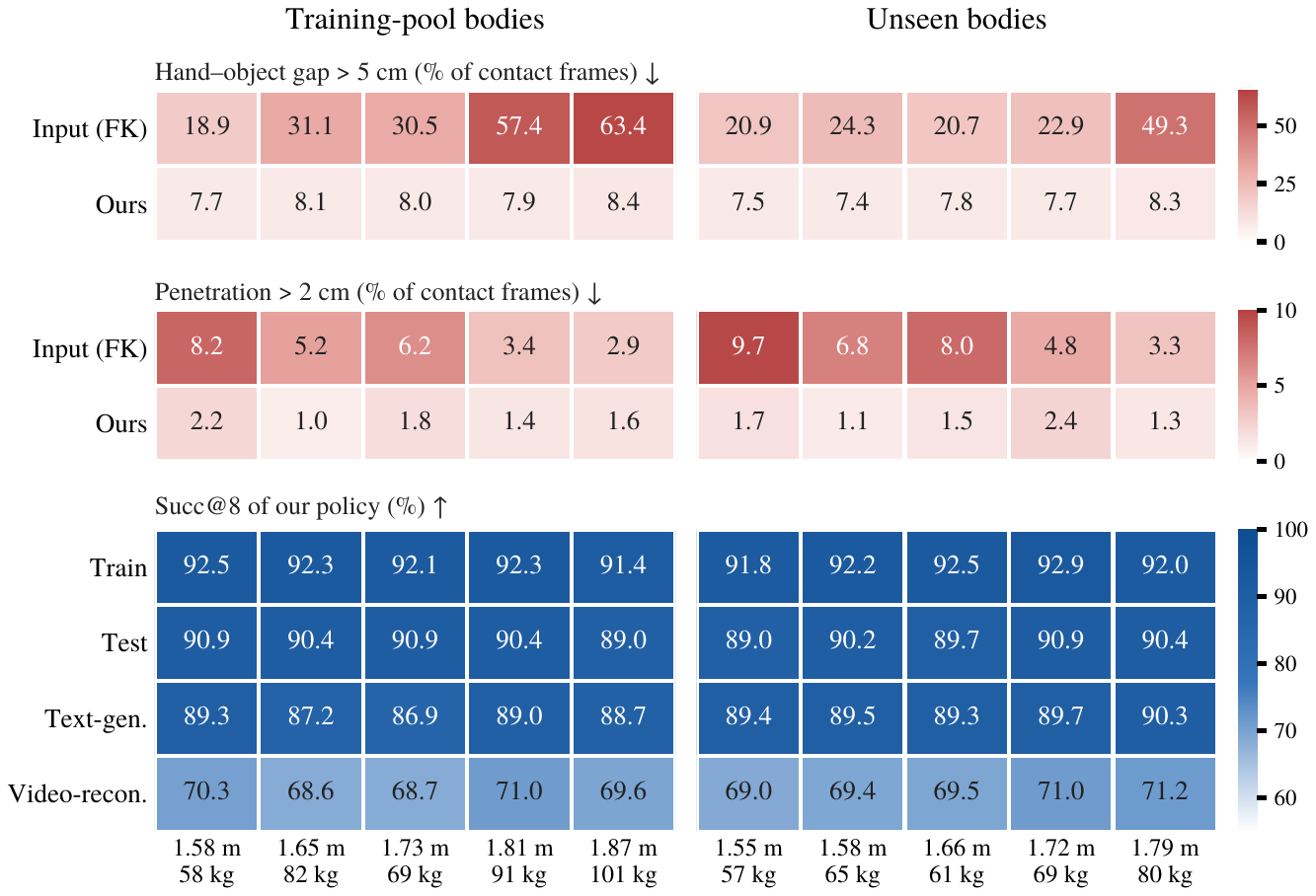}
    \caption{\textbf{Contact repair and execution success across bodies.} Five training-pool bodies and five unseen bodies are ordered by height. \textbf{Top:} percentage of reference-contact frames with a palm--object gap above 5\,cm. \textbf{Middle:} percentage with palm or forearm penetration above 2\,cm. Measurements compare FK-replayed inputs with simulated rollouts using identical collision geometry. \textbf{Bottom:} Succ@8 on each evaluation set.}
    \label{fig:bodies}
\end{figure}

\noindent\textbf{Generalization to unseen motion sources and objects.} 
Without additional policy training, UpMimic achieves 89.7\% Succ@8 on text-generated motions and 70.0\% on video-reconstructed motions (\cref{tab:main}). Text-generated motions introduce a new reference source using training objects, whereas video-reconstructed motions introduce both an unseen source and unseen objects. \Cref{fig:qualitative} illustrates execution across these combinations of reference source, object, and target body. Generalization uses the supplied reference and object geometry, including synthesized grasp guidance.

\noindent\textbf{Generalization across body shapes.} 
One policy executes interaction references on unseen bodies with performance comparable to training-pool bodies (\cref{tab:main}). On held-out captured motions, Succ@8 is 90.1\% on unseen bodies versus 90.3\% on training-pool bodies, with body errors of 4.03 cm in both pools. Across the five evaluated bodies within either pool, success varies by at most 2.4 percentage points on each evaluation set (\cref{fig:bodies}). These results support adapting interaction execution across the evaluated range of body shapes without per-target-body policy training or trajectory optimization.

\noindent\textbf{Repairing body-dependent contact errors.} We compare FK-replayed references with simulated rollouts using identical collision geometry. Across a diagnostic subset of 1,200 rollouts, including failed attempts, the proportion of required-contact frames with a palm–object gap above 5 cm decreases from 33.8\% to 7.9\%; penetration above 2 cm decreases from 5.9\% to 1.6\%. Input defects vary substantially with body shape, whereas rollout defects are comparatively consistent across bodies (\cref{fig:replay} and \ref{fig:bodies}). Measurements exclude fingers because references lack reliable finger motion.

\noindent\textbf{Simulated robot application.} To assess applicability to another morphology, we separately train a Unitree G1 policy with Inspire hands on kinematically retargeted references~\cite{yang2025omniretarget, zhang2026intermimicgen}. It achieves 91.2\% test success, 73.9\% on video-reconstructed motions, and 72.8\% on text-generated motions. This tests the formulation on another embodiment rather than zero-shot transfer of the human policy. G1 uses retargetable clips and a less restrictive contact criterion, so its rates are not directly comparable with \cref{tab:main}.

\begin{figure}[t]
    \centering
    \includegraphics[width=\linewidth]{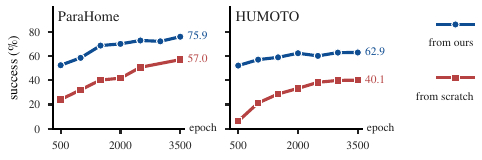}
    \caption{\textbf{Transfer through policy initialization.} Initializing from UpMimic improves learning on ParaHome and HUMOTO compared with training the same policy from scratch. Curves show per-attempt success on the respective training motions during adaptation.}
    \label{fig:parahome}
\end{figure}

\noindent\textbf{Transfer through policy initialization.}
We initialize learning on ParaHome~\cite{kim2024parahome} and HUMOTO~\cite{lu2025humoto}, two datasets excluded from pretraining that include multi-object and articulated interactions. Compared with training the same policy from scratch, initialization from UpMimic improves success throughout the
evaluated training schedule (\cref{fig:parahome}). After 3{,}500 epochs, per-attempt success on the training motions reaches 75.9\% versus 57.0\% on ParaHome and 62.9\% versus 40.1\% on HUMOTO. These results indicate that the learned policy provides a reusable initialization for adapting to new interaction datasets.

\subsection{Comparison with InterMimic}
\label{sec:exp:intermimic}
\input{tables/intermimic}
InterMimic~\cite{xu2025intermimic} trains subject-specific teachers to physically correct references before distilling a shared student. We compare its released student with a separately trained single-body UpMimic policy on 2,009 training and 155 test OMOMO motions having both source and teacher-corrected references. UpMimic trains only on source references. Both systems use a shared evaluator and contact labels but retain their own simulators, skeletons, and initialization; this is therefore a comparison of complete systems.

UpMimic achieves 98.1\% test Succ@8 on source references and 100.0\% on their teacher-corrected counterparts, compared with 38.1\% and 84.5\% for InterMimic (\cref{tab:intermimic}). Tracking errors are also lower under this evaluator. These results demonstrate that \method can learn without teacher-corrected training trajectories and execute both reference versions. They do not isolate the contribution of architecture from differences between the systems.

\subsection{Component Analysis}
\label{sec:exp:ablation}
\input{tables/ablation_success}

\begin{figure}[t]
    \centering
    \includegraphics[width=\linewidth]{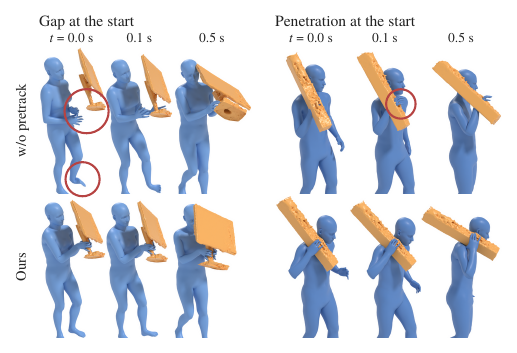}
    \caption{\textbf{Pretrack reduces initialization artifacts.} The first 0.5\,s of tracking on bodies of 1.55\,m (left) and 1.79\,m (right), without and with pretrack. Without preparation, a missed hand contact and distorted foot pose accompany monitor tipping (left), while initial hand penetration causes abrupt box rotation (right). Pretrack establishes contact before tracking, reducing these transients in the shown examples. Circles highlight the initialization errors and resulting object motion.}
    \label{fig:pretrackqual}
\end{figure}

\Cref{tab:ablation} evaluates component removals. Removing contact guidance drops grasp seeds and contact regions; removing adaptation paths drops the interaction encoders, feature adapter, and reference correction while directly fine-tuning the pretrained controller. Removing pretraining retains the architecture but initializes the body controller randomly.

\noindent\textbf{Contact guidance.} It improves captured-test success from 75.5\% to 90.1\%, text-generated success from 71.8\% to 89.7\%, and video-reconstructed success from 44.2\% to 70.0\%. Removing the adaptation package or pretraining reduces captured-test success to 74.6\% or 71.5\%, respectively. Removing these components together with pretrack and joint regularization yields 57.4\% test success and 25.8\% on reconstructed motions. These comparisons support the combined design without separately isolating the two adaptation paths.

\noindent\textbf{Pretrack and initialization.} \Cref{tab:quality} compares the complete preparation scheme with a policy trained without pretrack or contact-driven start sampling. On the evaluated subset, initial penetration above 2 cm occurs in 1.0\% versus 23.7\% of starts. During the first tracking second, missed required-hand contact decreases from 11.3\% to 1.5\%, and peak body and object jerk decrease from 727 to 266 and from 1,063 to 491 \(\mathrm{m/s^3}\), respectively (\cref{fig:pretrackqual}). First-second statistics use paired attempts in which both policies complete that interval. Pretrack adds an average of 0.72 s of simulated preparation time.

\begin{figure}[t]
    \centering
    \includegraphics[width=\linewidth]{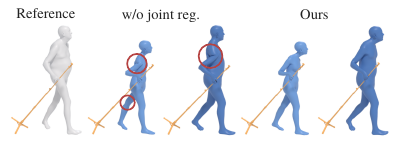}
    \caption{\textbf{Joint regularization improves articulation.} The same reference (grey) is executed on two unseen bodies of 1.59 and 1.84\,m, without joint regularization and with the full method. Circles highlight shoulder and upper-arm distortions and knee hyperextension in the unregularized rollouts. Each pair shows the shorter body on the left and the taller body on the right.}
    \label{fig:jointprior}
\end{figure}

\noindent{\textbf{Joint regularization.}} In policies trained on OMOMO, joint regularizers reduce peak excursion outside the statistical motion range from \(31.0^\circ\) to \(2.6^\circ\) and body rotation error from \(22.5^\circ\) to \(15.3^\circ\) (\cref{tab:quality}). \Cref{fig:jointprior} illustrates reduced shoulder twisting and knee hyperextension. The range is estimated from motion data rather than anatomical limits; training-motion success remains similar with and without regularization, at 93.4\% and 92.9\%.

\input{tables/ablation_quality}

%% file: tables/main_results.tex
\begin{table}[t]
\centering
\caption{\textbf{Single-policy execution across references and body shapes.} We evaluate one policy on five training-pool bodies and five unseen bodies. Succ@8 measures success within eight attempts ($\uparrow$); $E_h$ and $E_o$ measure body and object tracking errors in cm ($\downarrow$).}
\label{tab:main}
\small
\setlength{\tabcolsep}{3.5pt}
\resizebox{\linewidth}{!}{%
\begin{tabular}{lcccccc}
\toprule
 & \multicolumn{3}{c}{Training-pool bodies} & \multicolumn{3}{c}{Unseen bodies} \\
\cmidrule(lr){2-4}\cmidrule(lr){5-7}
Interactions & Succ@8 $\uparrow$ & $E_h$ $\downarrow$ & $E_o$ $\downarrow$ & Succ@8 $\uparrow$ & $E_h$ $\downarrow$ & $E_o$ $\downarrow$ \\
\midrule
Seen Object \& Seen Motion & 92.1 & 4.00 & 4.93 & 92.3 & 3.99 & 4.98 \\
Seen Object \& Unseen Motion & 90.3 & 4.03 & 5.54 & 90.1 & 4.03 & 5.61 \\
Seen Object \& Text-Gen~\cite{wang2026light} & 88.2 & 5.03 & 7.87 & 89.7 & 5.03 & 7.98 \\
Unseen Object \& Video-Recon~\cite{nvidia2026formhoi} & 69.6 & 5.15 & 6.33 & 70.0 & 5.08 & 6.30 \\
\bottomrule
\end{tabular}}
\end{table}

%% file: tables/intermimic.tex
\begin{table}[t]
\centering
\caption{\textbf{Comparison with InterMimic on OMOMO.} \emph{Src.}: source motions; \emph{Cor.}: references corrected by InterMimic's teachers. Rows give the references a policy is trained on $\rightarrow$ asked to track.}
\label{tab:intermimic}
\small
\setlength{\tabcolsep}{3pt}
\resizebox{\linewidth}{!}{%
\begin{tabular}{llcccccc}
\toprule
 & & \multicolumn{3}{c}{Train (2{,}009)} & \multicolumn{3}{c}{Test (155)} \\
\cmidrule(lr){3-5}\cmidrule(lr){6-8}
Method & Train $\rightarrow$ track & Succ@8 $\uparrow$ & $E_h$ $\downarrow$ & $E_o$ $\downarrow$ & Succ@8 $\uparrow$ & $E_h$ $\downarrow$ & $E_o$ $\downarrow$ \\
\midrule
InterMimic & Cor. $\rightarrow$ Cor. & 82.0 & 6.77 & 10.47 & 84.5 & 7.08 & 12.44 \\
InterMimic & Cor. $\rightarrow$ Src. & 34.7 & 9.21 & 15.26 & 38.1 & 10.18 & 17.08 \\
\midrule
\method & Src. $\rightarrow$ Cor. & 97.1 & 4.48 & 6.14 & \textbf{100.0} & 3.77 & \textbf{4.94} \\
\method & Src. $\rightarrow$ Src. & \textbf{99.3} & \textbf{3.10} & \textbf{4.36} & 98.1 & \textbf{3.20} & 5.15 \\
\bottomrule
\end{tabular}}
\end{table}

%% file: tables/ablation_success.tex
\begin{table}[t]
\centering
\caption{\textbf{Effect of component removal on completion.} Succ@8 (\%, higher is better) is evaluated on five unseen bodies. Removing adaptation paths also removes the interaction encoders. The final variant additionally removes pretrack and joint regularization. Each variant is trained to convergence.}
\label{tab:ablation}
\small
\setlength{\tabcolsep}{4pt}
\begin{tabular}{lcccc}
\toprule
Variant & Train & Test & Text-gen. & Video-recon.  \\
\midrule
\textbf{Full} & \textbf{92.3} & \textbf{90.1} & \textbf{89.7} & \textbf{70.0} \\
w/o contact guidance & 78.8 & 75.5 & 71.8 & 44.2 \\
w/o adaptation paths & 79.7 & 74.6 & 74.4 & 46.7 \\
w/o pretraining & 76.7 & 71.5 & 71.5 & 42.4 \\
w/o all of the above & 61.1 & 57.4 & 53.0 & 25.8 \\
\bottomrule
\end{tabular}
\end{table}

%% file: tables/ablation_quality.tex
\begin{table}[t]
\centering
\caption{\textbf{Ablation on execution quality} (lower is better). \emph{Pretrack:} row 1 is the starting state, rows 2--5 the first second of tracking. \emph{Joint regularizers:} policies trained on OMOMO.}
\label{tab:quality}
\small
\setlength{\tabcolsep}{5pt}
\begin{tabular}{lcc}
\toprule
& \textbf{Full} & w/o \\
\midrule
\multicolumn{3}{l}{\emph{Pretrack}} \\
Initial penetration $>$2\,cm (\%) & \textbf{1.0} & 23.7 \\
Missed required-hand contact (\%) & \textbf{1.5} & 11.3 \\
Body jerk peak (m/s$^3$) & \textbf{266} & 727 \\
Object jerk peak (m/s$^3$) & \textbf{491} & 1063 \\
Object surface error peak (cm) & \textbf{9.0} & 12.2 \\
\midrule
\multicolumn{3}{l}{\emph{Joint regularizers}} \\
Peak joint-range excess ($^\circ$) & \textbf{2.6} & 31.0 \\
Body rotation error ($^\circ$) & \textbf{15.3} & 22.5 \\
\bottomrule
\end{tabular}
\end{table}

%% file: sections/conclusion.tex
\section{Conclusion}
\label{sec:conclusion}
We presented UpMimic, a unified physics-based framework that uses a single policy to execute heterogeneous human--object interaction references across body shapes. By combining pretrained body control, object-relative grasp guidance, and jointly learned preparation and tracking, UpMimic repairs interaction errors during execution without subject-specific physical teachers or per-target-body trajectory optimization. Experiments demonstrate generalization to unseen body shapes, motion sources, and objects, while the learned policy also improves subsequent learning on new interaction datasets. These results show that a shared policy can both adapt interactions to new bodies and provide reusable skills for learning new interaction datasets.
UpMimic thus provides a practical basis for refining, completing, and reusing heterogeneous HOI data across body shapes.

\noindent\textbf{Limitations and future work.}
Our Unitree G1 experiment uses a separately trained policy and kinematically retargeted references, demonstrating applicability to another embodiment rather than direct transfer of the human policy. Extending grasp synthesis and control to account for differences in hand geometry and skeletal structure is a promising direction toward a single interaction policy across morphologies.

%% file: sections/appendix.tex
\section{Reward Terms}
\label{sec:appendix:reward}
\input{tables/reward_terms}
\Cref{tab:reward} lists every term of the reward in \cref{eq:reward} for the multi-body policy of \cref{sec:exp:main}.

\section{Reward and Control Definitions}
\label{sec:appendix:defs}
This section gives the forms that the main text describes in words.

\paragraph{Action model.}
The action sets the targets of joint PD controllers,
\begin{equation}
    q^\ast_t=\bar{q}+\Lambda\tanh(a_t),\qquad
    \tau_t=K_p\,(q^\ast_t-q_t)-K_d\,\dot{q}_t,
    \label{eq:pd}
\end{equation}
with a fixed offset $\bar{q}$, a per-joint scale $\Lambda$, joint positions and velocities $q_t$ and $\dot{q}_t$, PD gains $K_p$ and $K_d$, and the resulting joint torques $\tau_t$.

\paragraph{Body tracking.}
With $\mathcal{B}$ the non-finger links, $p^{b}_t$ and $R^{b}_t$ the position and orientation of link $b$, $\hat{p}^{\,b}_t$ and $\hat{R}^{\,b}_t$ those of the reference replayed on the body (\cref{eq:shapefk}), and $\angle(\cdot,\cdot)$ the angle of the relative rotation,
\begin{equation}
\begin{aligned}
    r^{\mathrm{p}}_t&=\exp\Bigl(-\alpha_p\,\tfrac{1}{|\mathcal{B}|}\textstyle\sum_{b\in\mathcal{B}}\lVert p^{b}_t-\hat{p}^{\,b}_t\rVert^2\Bigr),\\
    r^{\mathrm{R}}_t&=\exp\Bigl(-\alpha_R\,\tfrac{1}{|\mathcal{B}|}\textstyle\sum_{b\in\mathcal{B}}\angle\bigl(R^{b}_t,\hat{R}^{\,b}_t\bigr)\Bigr),
\end{aligned}
    \label{eq:bodytrack}
\end{equation}
and an analogous term on the squared angular-velocity error; \cref{tab:reward} lists $\alpha_p$ and $\alpha_R$.
During pretrack, the wrist of a hand with grasp demand $\eta^{h}_t$ (below) enters these means with weight $1-\eta^{h}_t$.

\paragraph{Grasp term.}
The grasp demand $\eta^{h}_t\in[0,1]$ of hand $h$ is one inside a grasp window of $h$, rises linearly over the 15 frames before it, returns to zero within five frames after it, and is zero otherwise.
For a hand with $\eta^{h}_t>0$,
\begin{equation}
    r^{\mathrm{grasp},h}_t=w_p\,e^{-\lVert\Delta p^{h}_t\rVert^2/\sigma_p^2}+w_R\,e^{-(\theta^{h}_t)^2/\sigma_R^2}+w_f\,e^{-\overline{\lVert\Delta f^{h}_t\rVert^2}/\sigma_f^2},
    \label{eq:grasp}
\end{equation}
where $\Delta p^{h}_t$ and $\theta^{h}_t$ are the position error and rotation angle of the wrist relative to the grasp seed, and $\overline{\lVert\Delta f^{h}_t\rVert^2}$ is the mean squared position error of the 15 finger joints and five fingertip surface points in the wrist frame.
The reward is $\eta^{h}_t\,r^{\mathrm{grasp},h}_t$ averaged over the hands with $\eta^{h}_t>0$, and zero if there is none.
The term has no component on finger joint angles: the fingers are rewarded only through positions, which a hand of another size can approach with different joint angles.

\paragraph{Finger-contact term.}
For the set $\mathcal{S}$ of the 15 finger segments of hand $h$, let $\mathcal{P}_s$ be sample points on the pad of segment $s$, $d_{\mathcal{O}}$ the signed distance to the object surface, $d(x,\mathcal{C}^{h}_t)$ the distance from $x$ to the nearest point of the contact region (\cref{eq:region}), and $[\cdot]_+=\max(\cdot,0)$. Then
\begin{equation}
\begin{aligned}
    e_s&=\min_{x\in\mathcal{P}_s}\bigl(\lvert d_{\mathcal{O}}(x)\rvert+[\,d(x,\mathcal{C}^{h}_t)-\epsilon\,]_+\bigr),\\
    r^{\mathrm{fc},h}_t&=\exp\Bigl(-\alpha_{\mathrm{fc}}\,\tfrac{1}{|\mathcal{S}|}\textstyle\sum_{s\in\mathcal{S}}e_s\Bigr),
\end{aligned}
    \label{eq:fingercontact}
\end{equation}
where the tolerance $\epsilon$ accounts for the spacing of the region points and is calibrated per motion and hand.
The hands are combined with the grasp demand as in the grasp term.

\paragraph{Interaction graph.}
For the non-finger links $b$ and the object surface points $x^{j}_t$, let $u_{bj}=p^{b}_t-x^{j}_t$, and let $\hat{u}_{bj}$ be the same vector in the reference, with the links of the recorded subject instead of the replay on the target body. Then
\begin{equation}
    r^{\mathrm{ig}}_t=\exp\Bigl(-\alpha_{\mathrm{ig}}\,\tfrac{1}{2}\textstyle\sum_{b,j}\bigl(\omega_{bj}+\hat{\omega}_{bj}\bigr)\lVert u_{bj}-\hat{u}_{bj}\rVert^2\Bigr),
    \label{eq:ig}
\end{equation}
where $\omega_{bj}\propto\max(\lVert u_{bj}\rVert,0.1\,\mathrm{m})^{-2}$ is normalized to sum to one over all pairs, and $\hat{\omega}_{bj}$ likewise from $\hat{u}_{bj}$, so that pairs in close proximity dominate.
During pretrack, the wrist and elbow of a hand with a grasp seed are left out.

\paragraph{Replay on the target body.}
The root trajectory in \cref{eq:shapefk} is shifted vertically by a constant $\Delta z(\beta)$ that places the lowest point of the body over the motion at the same floor height as for the neutral body; the body motion is computed online.

\paragraph{Contact regions.}
The contact region of hand $h$ at frame $t$ is the set
\begin{equation}
    \mathcal{C}^{h}_t=\bigl\{v\in\mathcal{V}\;:\;\lVert v-\hat{c}^{\,h}_t\rVert\le\hat{\rho}^{\,h}_t\bigr\},
    \label{eq:region}
\end{equation}
where $\mathcal{V}$ are the object surface points in the object frame and $(\hat{c}^{\,h}_t,\hat{\rho}^{\,h}_t)$ is a sphere around the reference palm that reaches its farthest fingertip.
With a sphere $(c^{h}_t,\rho^{h}_t)$ of the simulated hand, the hand covers its region if
\begin{equation}
    \kappa^{h}_t=\mathbf{1}\bigl[\exists\,v\in\mathcal{C}^{h}_t:\ \lVert v-c^{h}_t\rVert\le\rho^{h}_t\bigr]
    \label{eq:cover}
\end{equation}
equals one.
During training, $c^{h}_t$ is the mean of six hand points (the palm center, the distal links of the index, middle, and little finger, and the base and distal link of the thumb) and $\rho^{h}_t$ their mean distance from it; in evaluation, $c^{h}_t$ is the palm center, the midpoint of the wrist and the middle-finger base, and $\rho^{h}_t=\hat{\rho}^{\,h}_t$.

\paragraph{Grasp windows and seed frames.}
A hand is in contact while the sphere around the reference palm of \cref{eq:region} touches the object surface, and a grasp window spans a minimum number of frames.
The first seed frame of a window lies shortly after the onset of contact, or at the first frame if the motion starts in contact.
A further seed frame is added whenever the palm has moved by more than its own size, or the wrist has turned markedly and persistently, relative to the object.

\paragraph{Grasp seed synthesis.}
For every seed frame we synthesize a grasp of the hand alone against the collision geometry of the object, represented by a signed distance field.
Candidates start around the reference wrist pose, drawn back from the object surface, with the fingers in a relaxed pose.
They are refined with the optimization of \cref{sec:method:guidance}, whose contact energy acts on the finger pads and the palm.
Among the candidates that stay valid over the frames the seed is active for, with respect to the floor, the other part of an articulated object, and the grasp of the other hand, the one with the lowest energy is the grasp seed.

\paragraph{Pretrack.}
The stabilizing wrench applies
\begin{equation}
    f^{\mathrm{o}}_t=k_p\,(\hat{p}^{\mathrm{o}}-p^{\mathrm{o}}_t)-k_d\,v^{\mathrm{o}}_t-m^{\mathrm{o}}\mathbf{g}
    \label{eq:stabilizer}
\end{equation}
to the object, with $p^{\mathrm{o}}_t$, $v^{\mathrm{o}}_t$, and $m^{\mathrm{o}}$ its position, velocity, and mass, $\hat{p}^{\mathrm{o}}$ its reference position at the held frame, and $\mathbf{g}$ gravity; an analogous torque acts on its orientation.
The duration of the phase follows the distance $d$ between the palm and its target at the start,
\begin{equation}
    N=\operatorname{clip}\bigl(\operatorname{round}(2N_0\min(d/\rho_0,1)),\,N_{\min},\,N_{\max}\bigr),
    \label{eq:budget}
\end{equation}
with $N_0=15$, $\rho_0=0.15$\,m, and $(N_{\min},N_{\max})=(10,25)$ control steps; for two active hands the farther one decides.

\paragraph{Switch to tracking.}
The state at the end of pretrack is accepted as the first tracking frame only if
\begin{equation}
    \mathrm{accept}=\Bigl[\bigwedge_{h\in\mathcal{H}}\kappa^{h}\wedge(n^{h}\ge n_{\min})\Bigr]\wedge\neg\,\mathcal{T}(s),
    \label{eq:gate}
\end{equation}
where $\mathcal{H}$ are the hands in contact at the start frame, $\kappa^{h}$ is the region coverage of \cref{eq:cover}, $n^{h}$ counts the fingers in contact, $n_{\min}=2$ for a hand with a grasp seed (a hand in ordinary contact needs one touching hand link), and $\mathcal{T}(s)$ holds if the state $s$ meets a termination condition of tracking.
An episode starts at the first frame of a motion, shortly before a grasp window, or at a seed frame with probabilities 20\%, 40\%, and 40\%; without an eligible window or seed it starts at the first frame.
Changes of the grasp seed within a window are handled during tracking, where the next seed is blended in shortly before its seed frame.

\paragraph{Termination thresholds.}
During training, a tracking episode ends when one of the following holds:
(i) the position error of a non-finger link exceeds 0.5\,m;
(ii) the mean distance between corresponding object surface points exceeds a threshold of 0.5\,m for the objects of OMOMO, $2D$ for those of GRAB, and $\min(0.5\,\mathrm{m},\,2D)$ otherwise, with $D$ the diagonal of the object's bounding box;
(iii) the relative error of the interaction graph exceeds 2 for its worst pair;
(iv) a hand that the reference requires in contact touches the object with no finger for five consecutive frames;
(v) a contact that the reference forbids persists for three consecutive frames;
(vi) a required hand leaves its contact region (\cref{eq:cover}) for five consecutive frames;
(vii) the contact with a support surface disagrees with the reference for ten consecutive frames.
During pretrack, an episode ends when the body is more than 0.5\,m from the held frame or the object has drifted by more than 0.15\,m.
An unsafe start ends the episode at its first step, the object check applies from the second step, and the body check from the sixth.

\paragraph{Start states.}
At the start of pretrack, the shoulder and elbow angles of an arm are drawn around the reference within the natural range of these joints, a band built from AMASS and OMOMO as for \cref{eq:rangeprior} and widened to include the reference.
The wrist is then turned so that the palm faces the grasp seed, as far as the natural range of the wrist allows.
Among several draws we keep one that places the wrist near its reference position and keeps a clearance to the object, the scene, and the body.
An episode that starts before a grasp window starts up to 30 frames before it, never inside an earlier window of the same hand.

\paragraph{Joint regularizers.}
Let $\xi_j=\log\bigl(R_{\mathrm{pa}(j)}^{\top}R_j\bigr)\in\mathbb{R}^3$ be the rotation of joint $j$ relative to its parent $\mathrm{pa}(j)$ as a rotation vector, with $R_j$ the orientation of the link of $j$.
The joint-range prior penalizes the amount by which $\xi_j$ leaves a band $[l_j,u_j]$,
\begin{equation}
    c^{\mathrm{range}}_t=\sum_{j}\bigl\lVert[\,l_j-\xi_j\,]_++[\,\xi_j-u_j\,]_+\bigr\rVert_1 ,
    \label{eq:rangeprior}
\end{equation}
where the band spans the central 99\% of the data widened by $5^\circ$, and the knee extension bound is tightened to $5^\circ$.
The normalized rotation term is
\begin{equation}
    r^{\mathrm{nr}}_t=\exp\Bigl(-\tfrac{1}{2J}\textstyle\sum_{j=1}^{J}\angle\bigl(R_{\mathrm{pa}(j)}^{\top}R_j,\ \hat{R}_{\mathrm{pa}(j)}^{\top}\hat{R}_j\bigr)/s_j\Bigr),
    \label{eq:normrot}
\end{equation}
with $\hat{R}_j$ the reference orientations, $J=21$ the body joints, and $s_j$ the typical mobility of joint $j$ in the data.

\section{Implementation Details}
\label{sec:appendix:impl}
\paragraph{Observations.}
\input{tables/observations}
\Cref{tab:obs} lists the inputs of the policy.
Body quantities are expressed in the heading frame of the root and finger quantities in the frame of their wrist.
The reference is observed at two future frames, 1 and 16 control steps ahead.
The object geometry is encoded with a basis point set~\cite{prokudin2019bps}: for 256 fixed basis points in a box around the body, the input holds the vector to the nearest object surface point and the difference between this vector in the reference and in the simulation.
The policy receives no object class label and no history other than its previous action.
The critic receives the same inputs as the actor and is an MLP with four hidden layers of 1024 units.
All inputs are normalized with running statistics and clipped to $[-5,5]$.

\paragraph{Networks.}
The body controller is an MLP with six hidden layers of 1024 units and ReLU activations.
The interaction encoders have hidden sizes $[512,512,256]$ for the body group and $[256,256,128]$ for the object and hand groups; the fusion trunk has sizes $[512,512,256]$.
The feature adapter maps the 256-dimensional fused feature through 128 units to the 1024-dimensional residual of \cref{eq:adapter}.
The reference-correction head outputs 117 values, a 3D position offset and a 6D rotation offset for each of 13 upper-body links, bounded by $0.25\tanh(\cdot)$; the same offset is applied to both observed future reference frames.
Each finger head outputs 45 joint targets.

\paragraph{Pretrained body controller.}
The body controller is trained before any interaction data is used, on 13{,}607 motions of AMASS~\cite{mahmood2019amass} in the split of PHC~\cite{luo2023phc}, with 378 body shapes of the AMASS subjects.
Each environment simulates one of these bodies, and motions are replayed on it as in \cref{eq:shapefk}.
The controller observes the state of the non-finger links, the reference at two future frames, the gender and shape coefficients, and its previous action (1{,}464 values) and outputs the 63 body targets; the fingers are held fixed.
Its reward consists of exponential kernels on link position, rotation, velocity, and angular velocity and on root height, and a cost on the action rate.
An episode ends when a link is more than 0.25\,m from its reference.
It is trained with PPO for 12{,}000 epochs on 4 GPUs with 4096 environments each.

\paragraph{Simulation and control.}
In scenes with large or articulated objects, a start frame at which the reference body would start inside an object is disabled, and sampling falls back to the remaining start frames of that motion.
PD gains $(K_p,K_d)$ are $(800,80)$ for hips, knees, and ankles, $(1000,100)$ for the torso, $(500,50)$ for toes, neck, and shoulders, $(300,30)$ for elbows and wrists, and $(100,10)$ for the fingers.
The pretrack stabilizer of \cref{eq:stabilizer} uses $k_p=300$ and $k_d=52$ for position and $400$ and $40$ for orientation.

\paragraph{Humanoid model.}
The humanoid has 52 links and 153 actuated degrees of freedom, 63 for the body and 45 for each hand.
For a body shape $\boldsymbol{\beta}$ we build it from the SMPL-X model following PHC~\cite{luo2023phc}: joint positions come from the shaped skeleton, and each link carries a capsule or box fitted to the vertices skinned to it.
The mass of a link is the volume of its part of the shaped mesh at a density of 1000\,kg/m$^3$.
The hands are built from the shaped mesh like the other links, so their size follows the body; the grasp seeds, contact labels, and fingertip landmarks are defined once on the hand of the neutral shape and used unchanged on every body.
Body joints have no range limits other than the joint-range prior of \cref{eq:rangeprior}; finger joints have fixed range limits.
Collisions between links of the same limb are disabled; the two hands collide with each other and with the rest of the body.

\paragraph{Objects.}
Every object is a rigid body, or several rigid bodies connected by joints.
Its collision geometry is a convex decomposition of the object mesh.
Masses are set per object from estimates of the real object and range from 0.007 to 30\,kg.
The mop and the vacuum cleaner of OMOMO consist of two bodies connected by a spherical and a revolute joint, with joint limits at the 1st and 99th percentile of the training data.
Friction coefficients are 1.0 between the body and an object, 0.5 between an object and the floor, and 0.75 between the feet and the floor; restitution is 0.05 for objects and zero otherwise.
Rewards and errors use 256 points sampled on the surface of each object.
No domain randomization is used: masses, friction, and observations are not perturbed, and no external pushes are applied.

\paragraph{Training.}
We train with PPO using 4096 environments per GPU on 32 GPUs, a rollout horizon of 32 steps, discount $\gamma=0.99$, GAE $\lambda=0.95$, clip range 0.2, and entropy coefficient 0.005.
The pretrained body controller is fine-tuned with learning rate $2\times10^{-5}$ and a frozen input normalizer.
Each update makes two passes over the transitions collected per GPU, in mini-batches of 16{,}384.
The new modules of the actor use learning rate $5\times10^{-4}$ for weight matrices and $10^{-4}$ for the remaining parameters, the reference-correction head a ten times larger rate, and the critic $10^{-4}$.
Gradients are clipped at norm 50.
The action distribution is a Gaussian with a fixed standard deviation of 0.055 for body and finger targets.
Rewards and advantages are normalized with running statistics.
The training pool contains 504 bodies including the neutral shape, and every pair of body and object is assigned at least one environment.
The policy of \cref{sec:exp:main} and all variants of \cref{sec:exp:ablation} use this setting.
Each of them is first trained on OMOMO alone on 8 GPUs (7{,}500 epochs for the full policy, 7{,}000 for the variants, and 5{,}400 for the variant without adaptation paths) and then on all datasets: the full policy for about two days, the variants until their success stops improving.
The OMOMO policy compared with InterMimic in \cref{sec:exp:intermimic} is trained separately on 8 GPUs with a single body.

\section{Evaluation Details}
\label{sec:appendix:eval}
\paragraph{Data.}
\input{tables/data_curation}
\input{tables/dataset_stats}
Imperfect contacts stay in the data: penetration and misplaced contacts of the hands and arms, shallow penetration of the body, and missing finger motion.
Clips are excluded when the simulation cannot represent their interaction (an object that moves or rests without a contact or support that could explain it, or a part that the object model lacks), when the reference contains severe tracking artifacts (trajectory jumps, an object that follows the hand across a persistent gap, or deep penetration of the body), or when they duplicate other clips (\cref{tab:curation}); the rules read only the reference and the object model, never the outcome of a policy.
Most exclusions of FORM-HOI follow from the missing scene model, which leaves objects resting on furniture without support, and from the dataset's own quality marks.
\Cref{tab:datastats} summarizes the remaining training data.
A training shape within 5\,mm (vertex root mean square) of a shape already in the pool is left out, and no unseen subject is within 5\,mm of a training body.
The text-generated set holds one LIGHT~\cite{wang2026light} motion per text description of an OMOMO interaction; the descriptions include those of training motions, while the generated body and object trajectories are new.

\paragraph{Protocol.}
Pretrack runs only if a hand is already in contact at the first frame, and when its time expires the policy always proceeds to tracking: the conditions for accepting the transition are a training-time termination and do not decide success.
An attempt tracks at most 600 frames (20\,s); time spent in pretrack does not count toward this budget.

\paragraph{Success criterion.}
An attempt succeeds if it reaches the end of the motion or of this budget without any of the following:
the mean position error of the 22 non-finger links exceeds 0.5\,m;
the mean distance between corresponding object surface points exceeds the threshold used in training;
a hand that the reference requires in contact touches the object with none of its links for ten consecutive frames;
the contact with a support surface disagrees with the reference for ten consecutive frames;
or, for ten consecutive frames, the contact region of a required hand (\cref{eq:region}) contains no point inside the sphere of the simulated hand.
The last condition ties the contact to the part of the object that the reference touches: holding the object elsewhere does not count.
Among the eight attempts of a motion we select a successful one, the one with the highest mean reward; if all fail, the one that survives longest.
$E_h$ and $E_o$ are averaged over the frames of the selected attempt, with 256 surface points per object.

\paragraph{Results per dataset.}
\input{tables/per_source}
\Cref{tab:persource} splits the first two rows of \cref{tab:main} by dataset, on the unseen bodies.
Success is lowest on BEHAVE, IMHD, and NeuralDome, whose references are reconstructed from RGB-D or multi-view video and carry the largest object errors.
On all three evaluation sets, most failed attempts end on the object error, followed by a hand leaving its contact region.

\paragraph{Evaluation on all candidates.}
\input{tables/unfiltered}
\Cref{tab:unfiltered} evaluates the policy on all candidate motions of the two unseen sources, including the excluded ones; its inputs are rebuilt for all candidates, so the numbers on the kept motions differ slightly from \cref{tab:main}.

\paragraph{Long sequences.}
\input{tables/full_length}
HiPHI sequences last about one minute on average and FORM-HOI sequences 26\,s, whereas 99\% of the clips of the other captured datasets are shorter than the 600 frames that the protocol tracks.
To show how the policy performs over complete long sequences, \cref{tab:fulllength} also evaluates HiPHI and FORM-HOI without this limit, with the same policy, bodies, and criterion.
Over the complete HiPHI sequences, 77.0\% of the training and 76.9\% of the test motions succeed, and the selected attempts complete 88.6\% of a sequence on average; on FORM-HOI, 64.4\% succeed and 80.8\% of a sequence is completed.
Success on the other datasets is unchanged, and the comparison with InterMimic involves only OMOMO clips, all shorter than 600 frames.

\paragraph{Single-body and multi-body policy.}
\input{tables/single_body}
\Cref{tab:singlebody} compares the multi-body policy with a policy trained with the same data on the neutral body alone, both evaluated on that body.
Training on 504 bodies does not reduce success on a single one.

\paragraph{Unitree G1.}
The references of the G1 policy are the robot motions of InterMimicGen~\cite{zhang2026intermimicgen}, complemented by OMOMO mop and vacuum clips that we retarget ourselves (13{,}612 training and 433 test interactions); the video-reconstructed and the text-generated motions are retargeted to the robot with OmniRetarget~\cite{yang2025omniretarget} (1{,}340 and 3{,}158 motions for which the retargeting succeeds).
The contact criterion is looser than for the human bodies: a hand that the reference requires in contact must touch the object with any of its links, without the test on the contact region.
The robot has 29 body joints and two Inspire hands with 12 finger joints each; six joints of each hand are driven and the others follow them, so the action has 41 values.
Simulation runs at 240\,Hz and control at 60\,Hz.
The G1 rates in the main text track at most 600 control steps (10\,s) per attempt; over complete sequences, the G1 policy reaches 79.2\% test success, 42.3\% on video-reconstructed motions, and 72.8\% on text-generated motions, whose clips are at most 10\,s long. As for the human bodies, the difference comes from the long HiPHI and video-reconstructed sequences.
Objects are scaled to the size of the robot, by about 0.74.
The policy is trained on 32 GPUs with 4096 environments each; \cref{tab:g1persource} lists its results per dataset within 10\,s and over complete sequences.
\input{tables/g1_per_source}

\paragraph{Initialization for new datasets.}
For the experiment of \cref{fig:parahome}, the additional policy inputs required by the new scenes start at zero, so that training begins from the behavior of the initializing policy; the first 50 epochs update only the critic.
ParaHome contains 22 objects, 8 of them articulated, and HUMOTO adds articulated objects such as a laptop and drawers.
A scene contains several objects, and each hand can act on a different one; the policy for these datasets therefore has one object input per hand and additional inputs that describe the other objects of the scene and their relation to the body.
Articulated objects are simulated with joints whose limits are the 1st and 99th percentile of the recorded joint values, and parts of the same object do not collide with each other.
Both policies of \cref{fig:parahome} are trained with the neutral body on 16 GPUs with 2048 environments each, and the initializing policy is our policy trained with this body.
The training sets were revised during the runs; at 3{,}500 epochs the evaluation covers 1{,}047 ParaHome and 564 HUMOTO training motions.
Both curves report per-attempt success on the training motions, evaluated every 500 epochs, with one attempt per motion for training from scratch and eight for the initialized policy.

\paragraph{Comparison with InterMimic.}
Both methods are scored by one evaluator on a separate, paired OMOMO split with 2{,}009 training clips and 155 held-out clips of subject 14.
An attempt fails if the mean body or object-surface error exceeds 0.5\,m, or if a hand that the contact labels of both methods require in contact has no contact with the object for more than ten consecutive frames.
Errors are averaged over the scored frames of the selected attempt of each motion, using 256 surface points per object.

\paragraph{Component analysis.}
All variants of \cref{tab:ablation} are trained on the same data and bodies as the full policy and evaluated with the protocol above on the five unseen bodies.
We report success only: the errors of a failed attempt cover the frames before it ends, so $E_h$ and $E_o$ are not comparable between policies with different success rates.

\paragraph{Pretrack analysis.}
The pretrack rows of \cref{tab:quality} cover a uniform subset, one in four, of the training and test motions on which the full policy enters pretrack, on the five unseen bodies.
Initial penetration is measured in the reset state, before any action, as the deepest point of the body's collision geometry inside an object or its support.
Among pretrack attempts that enter tracking, the mean simulated preparation time is 0.72\,s.

\paragraph{Joint-range excess.}
For every joint we take the statistical band of its local rotation in the training data and report the largest amount by which a joint leaves this band during an attempt.
The policies of this study are evaluated with the criterion of \cref{sec:exp:setup} on five bodies; their success rates are not comparable with \cref{tab:intermimic}, which uses another policy, a single body, and the evaluator shared with InterMimic.
The collision-based measurements concern simulator geometry and do not guarantee a penetration-free skinned surface.

%% file: tables/reward_terms.tex
\begin{table*}[t]
\centering
\small
\setlength{\tabcolsep}{5pt}
\caption{\textbf{Reward terms.} Weights $w_i$ and costs $\lambda_j$ of \cref{eq:reward}. Phase: T = tracking, P = pretrack. Errors are in meters and radians; $\bar{e}$ denotes a mean over the tracked links or points.}
\label{tab:reward}
\resizebox{\linewidth}{!}{%
\begin{tabular}{llcl}
\toprule
Group & Term & Weight (T / P) & Form \\
\midrule
Body & Link position & 0.375 / 0.375 & $\exp(-120\,\bar{e}_p)$, $\bar{e}_p$ mean squared position error \\
 & Link rotation & 0.3 / 0.3 & $\exp(-2.5\,\bar{\theta})$ \\
 & Link angular velocity & 0.075 / 0.075 & $\exp(-0.1\,\bar{e}_\omega)$ \\
 & Normalized rotation (\cref{eq:normrot}) & 0.3 / 0.3 & 21 joints, $s_j\ge 3^\circ$ \\
\midrule
Object & Position & 0.3 / 0.075 & $\exp(-(e/w)^2)$, $w=\max\bigl(0.1\min(1,r/0.25)^{0.3},\,0.005\bigr)$ for object radius $r$ \\
 & Rotation & 0.6 / 0.15 & $\tfrac12 e^{-\theta/0.15}+\tfrac12 e^{-\theta/0.5}$ \\
 & Surface points & 0.3 / 0.075 & $\exp(-\bar{d}/w)$, base width 0.06 with the same size rule \\
 & Linear, angular velocity & 0.1, 0.1 / -- & $\exp(-48\,\bar{e}_v)$, $\exp(-\tfrac{4}{3}\,\bar{e}_\omega)$, in the root heading frame \\
\midrule
Interaction & Interaction graph (\cref{eq:ig}) & 0.5 / 0.5 & $\alpha_{\mathrm{ig}}=\ln 2/(0.14)^2$ \\
 & Support interaction graph & 0.25 / -- & same form, half-error 0.03 \\
 & Contact graph & 0.5 / 0.5 & product form of InterMimic~\cite{xu2025intermimic} \\
 & Grasp (\cref{eq:grasp}) & 1.0 / 1.0 & $w_p=w_R=w_f=0.2$, $\sigma_p=0.05$, $\sigma_R=0.45$, $\sigma_f=0.01$ \\
 & Finger contact (\cref{eq:fingercontact}) & 0.4 / 0.4 & $\alpha_{\mathrm{fc}}=50$ \\
\midrule
Costs & Joint-range prior (\cref{eq:rangeprior}) & 0.75 & linear excess outside the band \\
 & Action rate, body & 0.1 & $\lVert q^\ast_t-q^\ast_{t-1}\rVert^2$ \\
 & Action rate, fingers & 0.3 & same, finger joints \\
 & Idle-hand rest pose & 0.1 & clipped squared deviation from the rest pose \\
 & Foot-contact mismatch & 0.1 & $\sum\lvert c^{\mathrm{sim}}-c^{\mathrm{ref}}\rvert$ over foot links \\
 & Power & $10^{-5}$ & $\sum\lvert\tau\,\dot{q}\rvert$ \\
 & Joint acceleration & $2\times10^{-5}$ & mean squared joint acceleration \\
\bottomrule
\end{tabular}}
\end{table*}

%% file: tables/observations.tex
\begin{table}[t]
\centering
\caption{\textbf{Policy inputs} (5{,}112 values). The object inputs have two slots, the second for the other part of a two-part object and zero otherwise; the basis point set encodes the first.}
\label{tab:obs}
\small
\setlength{\tabcolsep}{4pt}
\begin{tabular}{llr}
\toprule
Group & Input & Dim. \\
\midrule
Body & State of the non-finger links & 328 \\
 & State of the finger links & 463 \\
 & Reference at two future frames & 1056 \\
 & Gender and 16 shape coefficients & 17 \\
 & Previous action & 153 \\
 & Phase and pretrack progress & 3 \\
\midrule
Object & Pose and velocity & 32 \\
 & Reference pose at two future frames & 98 \\
 & Basis point set, simulation and reference & 1536 \\
 & Mass, inertia, center of mass & 22 \\
 & Body--object offsets & 132 \\
 & Contact labels and measured contacts & 156 \\
 & Contact forces & 52 \\
 & Support surface & 154 \\
\midrule
Hands & Grasp seed targets, both hands & 580 \\
 & Grasp-window indicator & 2 \\
 & Contact region, both hands & 28 \\
 & Finger-pad distances to object and region & 300 \\
\bottomrule
\end{tabular}
\end{table}

%% file: tables/data_curation.tex
\begin{table}[t]
\centering
\caption{\textbf{Scope of the references.} Clips excluded per group of rules (counted under the first rule that applies) and clips kept. Penetration and misplaced contacts of the hands and arms are not reasons for exclusion. Body penetration is not checked for the text-generated motions.}
\label{tab:curation}
\small
\setlength{\tabcolsep}{3pt}
\resizebox{\linewidth}{!}{%
\begin{tabular}{lrrrrrrr}
\toprule
Dataset & Cand. & Incons. & Unsupp. & Obj.\ model & Body pen. & Other & Kept \\
\midrule
OMOMO & 5{,}761 & 379 & 374 & 201 & 9 & 22 & 4{,}776 \\
GRAB & 1{,}347 & 37 & 0 & 0 & 0 & 19 & 1{,}291 \\
BEHAVE & 1{,}766 & 316 & 177 & 53 & 257 & 32 & 931 \\
NeuralDome & 1{,}491 & 215 & 44 & 69 & 144 & 145 & 874 \\
IMHD & 595 & 187 & 3 & 56 & 21 & 59 & 269 \\
InterCap & 301 & 70 & 3 & 0 & 18 & 16 & 194 \\
HiPHI & 7{,}014 & 1{,}215 & 58 & 0 & 109 & 0 & 5{,}632 \\
\midrule
Train + test & 18{,}275 & 2{,}419 & 659 & 379 & 558 & 293 & 13{,}967 \\
\midrule
FORM-HOI & 4{,}135 & 629 & 1{,}106 & 0 & 53 & 862 & 1{,}485 \\
Text-generated & 4{,}865 & 1{,}216 & 429 & 100 & -- & 0 & 3{,}120 \\
\bottomrule
\end{tabular}}
\end{table}

%% file: tables/dataset_stats.tex
\begin{table}[t]
\centering
\caption{\textbf{Training data.} Objects, training and test motions, and total hours of the training motions.}
\label{tab:datastats}
\small
\setlength{\tabcolsep}{4pt}
\begin{tabular}{lrrrr}
\toprule
Dataset & Obj. & Train & Test & Hours \\
\midrule
OMOMO & 15 & 4{,}633 & 143 & 7.6 \\
GRAB & 50 & 1{,}252 & 39 & 3.5 \\
BEHAVE & 18 & 903 & 28 & 2.1 \\
InterCap & 9 & 188 & 6 & 0.4 \\
NeuralDome & 20 & 848 & 26 & 1.8 \\
IMHD & 7 & 261 & 8 & 0.5 \\
HiPHI & 38 & 5{,}464 & 168 & 95.8 \\
\midrule
All & 157 & 13{,}549 & 418 & 111.5 \\
\bottomrule
\end{tabular}
\end{table}

%% file: tables/per_source.tex
\begin{table}[t]
\centering
\caption{\textbf{Results per dataset} on the unseen bodies. Succ@1 is the success of a single attempt (\%), $E_h$ and $E_o$ are in cm.}
\label{tab:persource}
\small
\setlength{\tabcolsep}{3pt}
\resizebox{\linewidth}{!}{%
\begin{tabular}{lrccccrcccc}
\toprule
 & \multicolumn{5}{c}{Train} & \multicolumn{5}{c}{Test} \\
\cmidrule(lr){2-6}\cmidrule(lr){7-11}
Dataset & Motions & Succ@1 & Succ@8 & $E_h$ & $E_o$ & Motions & Succ@1 & Succ@8 & $E_h$ & $E_o$ \\
\midrule
OMOMO & 4{,}633 & 94.7 & 98.3 & 3.60 & 5.11 & 143 & 88.8 & 96.6 & 3.79 & 6.16 \\
GRAB & 1{,}252 & 92.1 & 97.7 & 3.00 & 3.39 & 39 & 87.6 & 96.9 & 2.86 & 3.45 \\
BEHAVE & 903 & 58.1 & 72.4 & 4.96 & 9.96 & 28 & 45.2 & 59.3 & 5.69 & 13.07 \\
InterCap & 188 & 81.9 & 91.7 & 4.94 & 7.73 & 6 & 84.2 & 96.7 & 4.99 & 7.15 \\
NeuralDome & 848 & 75.2 & 87.6 & 4.15 & 6.81 & 26 & 64.2 & 79.2 & 4.18 & 7.46 \\
IMHD & 261 & 73.4 & 81.2 & 4.13 & 10.19 & 8 & 60.6 & 75.0 & 4.12 & 11.44 \\
HiPHI & 5{,}464 & 80.1 & 90.5 & 4.31 & 3.78 & 168 & 79.1 & 90.1 & 4.17 & 3.78 \\
\midrule
All & 13{,}549 & 84.3 & 92.3 & 3.99 & 4.98 & 418 & 79.7 & 90.1 & 4.03 & 5.61 \\
\bottomrule
\end{tabular}}
\end{table}

%% file: tables/unfiltered.tex
\begin{table}[t]
\centering
\caption{\textbf{Evaluation on all candidates.} Succ@8 (\%) on the five training-pool bodies for all candidate motions, and for the motions kept and excluded.}
\label{tab:unfiltered}
\small
\setlength{\tabcolsep}{5pt}
\begin{tabular}{lrccc}
\toprule
Source & Motions & All & Kept & Excluded \\
\midrule
Text-generated & 4{,}865 & 80.4 & 90.0 & 63.2 \\
Video-reconstructed & 4{,}135 & 50.2 & 69.3 & 39.5 \\
\bottomrule
\end{tabular}
\end{table}

%% file: tables/full_length.tex
\begin{table}[t]
\centering
\caption{\textbf{Long sequences} on the unseen bodies. Succ@8 (\%) within the 600 frames of the protocol and over the complete sequence, and the share of a sequence that the selected attempt completes (\%). Mean length is the average duration of the sequences.}
\label{tab:fulllength}
\small
\setlength{\tabcolsep}{4pt}
\resizebox{\linewidth}{!}{%
\begin{tabular}{lrrccc}
\toprule
 & & & \multicolumn{2}{c}{Succ@8} & \\
\cmidrule(lr){4-5}
 & Motions & Mean length & 600 frames & Full & Completed \\
\midrule
HiPHI, train & 5{,}464 & 63.1\,s & 90.5 & 77.0 & 88.6 \\
HiPHI, test & 168 & 63.5\,s & 90.1 & 76.9 & 88.7 \\
FORM-HOI & 1{,}485 & 26.0\,s & 70.0 & 64.4 & 80.8 \\
\bottomrule
\end{tabular}}
\end{table}

%% file: tables/single_body.tex
\begin{table}[t]
\centering
\caption{\textbf{Single-body and multi-body policy.} Succ@8 (\%) on the one body that the single-body policy is trained on.}
\label{tab:singlebody}
\small
\setlength{\tabcolsep}{5pt}
\begin{tabular}{lcccc}
\toprule
Policy & Train & Test & Text-gen. & Video-recon. \\
\midrule
Single-body & 92.7 & 91.4 & 89.7 & 69.8 \\
\textbf{Ours (multi-body)}& \textbf{93.2} & \textbf{91.9} & \textbf{89.9} & \textbf{71.4} \\
\bottomrule
\end{tabular}
\end{table}

%% file: tables/g1_per_source.tex
\begin{table}[t]
\centering
\caption{\textbf{Unitree G1: Succ@8 per dataset} (\%) within 600 control steps (10\,s, the protocol of the main text) and over the complete sequence.}
\label{tab:g1persource}
\small
\setlength{\tabcolsep}{4pt}
\resizebox{\linewidth}{!}{%
\begin{tabular}{lrccrcc}
\toprule
 & \multicolumn{3}{c}{Train} & \multicolumn{3}{c}{Test} \\
\cmidrule(lr){2-4}\cmidrule(lr){5-7}
Dataset & Motions & 10\,s & Full & Motions & 10\,s & Full \\
\midrule
OMOMO & 4{,}606 & 92.7 & 92.8 & 143 & 93.7 & 93.7 \\
GRAB & 1{,}181 & 96.8 & 95.9 & 37 & 100.0 & 100.0 \\
BEHAVE & 826 & 75.1 & 74.5 & 28 & 89.3 & 89.3 \\
InterCap & 190 & 84.2 & 83.7 & 7 & 71.4 & 71.4 \\
NeuralDome & 940 & 78.3 & 78.5 & 32 & 68.8 & 68.8 \\
IMHD & 308 & 77.6 & 77.3 & 7 & 57.1 & 57.1 \\
HiPHI & 5{,}561 & 93.5 & 68.2 & 179 & 93.9 & 64.8 \\
\midrule
All & 13{,}612 & 90.9 & 80.4 & 433 & 91.2 & 79.2 \\
\midrule
Video-recon. & -- & -- & -- & 1{,}340 & 73.9 & 42.3 \\
Text-gen. & -- & -- & -- & 3{,}158 & 72.8 & 72.8 \\
\bottomrule
\end{tabular}}
\end{table}